\pdfoutput=1
\documentclass[11pt,letterpaper]{article}
\usepackage{researchpreprint}
\hypersetup{pdftitle={Identical Schedules with Different Accuracy: Evaluation of Time Quantum Prediction for Round Robin Scheduling Using Cluster Traces},pdfauthor={Zachary A. Hampton and Bilal M. Khan}}
\begin{document}
\preprinttitle{Identical Schedules with Different Accuracy:\\Evaluation of Time Quantum Prediction\\for Round Robin Scheduling Using Cluster Traces}
  {Zachary A. Hampton and Bilal M. Khan}
  {School of Computer Science and Engineering, California State University, San Bernardino\\[2pt]\{Zachary.Hampton, Bilal.Khan\}@csusb.edu}
\begin{abstract}
Exact-match evaluation of time quantum prediction for Round Robin (RR) scheduling measures how often a predicted quantum matches a label from offline simulation. On the Alibaba and Google cluster traces across two grids of candidate quanta per trace, we compared two selection rules that produced identical schedules for every evaluated test batch, yet their exact-match accuracies differed by as much as 90.90 percentage points. The largest difference occurred on the wider grid for the Google trace (24,982 evaluated test snapshots). Always choosing the largest candidate matched 0\% of the labels, whereas choosing the smallest candidate long enough to finish the longest job in one turn matched 90.90\%. Both rules minimized mean completion time in 91.37\% of cases. The gap arises because the benchmark credits only the smallest quantum that minimizes mean completion time. Breaking ties in favor of the largest such quantum reverses the accuracy ranking without changing either schedule. We also construct two queues with the same first 32 jobs and no optimal quantum in common. Even a perfect prediction for the visible batch can therefore lead to a suboptimal choice for the full queue.
\end{abstract}

\section{Introduction}

In Round Robin (RR) scheduling, the scheduler gives each job a turn of at most one time quantum and moves unfinished jobs to the back of the queue. Different quanta can produce the exact same schedule. For example, consider two ready jobs requiring four and six seconds, in that order. With either a ten-second or a twenty-second quantum, the jobs finish at four and ten seconds, respectively. If these are the only two available quanta and the benchmark breaks ties in favor of the smaller quantum, predicting ten seconds earns full credit while predicting twenty seconds earns none.

\citet{saeidi2012} formulated quantum selection as an optimization problem for known burst times. \citet{zouaoui2019} compared neural network estimates with optimal quanta for generated batches of ten jobs. Using batches of jobs drawn from cluster traces, we examine how much a prediction score can change when the schedule itself remains the same.

Prediction error and decision cost measure different properties \citep{elmachtoub2017}, and the choice of score determines which claims a benchmark can support \citep{salaudeen2025}. Here we substitute one selection rule for another that gives every job the same completion time. Any difference in accuracy between the two rules then reflects only agreement with a labeling convention rather than schedule quality.

We also ask whether the optimal quantum for a short batch remains optimal for the full queue. To answer this, we construct two queues with identical visible inputs and no optimal quantum in common (\textbf{Section~\ref{sec:4.3}}).

\clearpage

\section{Methods}

\subsection{Problem formulation and performance metrics}

Let $Q$ be a finite grid of candidate positive time quanta. At a scheduling decision, a snapshot $s$ records the state of the ready queue. For each candidate $q$ in $Q$, the simulator runs RR with that quantum until the batch finishes. Let $T(s,q)$ denote the mean completion time measured from the snapshot and $T^*(s)$ its minimum over the grid. The recorded label is the smallest quantum attaining that minimum. Exact-match accuracy credits this label alone, whereas the optimal-choice rate credits any quantum attaining that minimum (any minimizer). We also average relative regret over the snapshots, defining the relative regret for each snapshot as
\[
R(s,q) = \frac{T(s,q)-T^*(s)}{T^*(s)}.
\]

\subsection{Fixed and covering rules for quantum selection}\label{sec:2.2}

The fixed rule selects the largest candidate $M$ in $Q$. The covering rule selects the smallest candidate at least as large as the longest remaining duration $D$ in the batch, so that every job can finish in one turn. If no candidate covers $D$, the covering rule selects $M$.

Suppose that all jobs are ready at the snapshot, no more jobs arrive, and switching costs are zero. If $D>M$, both rules choose $M$. Otherwise, each rule lets every job finish on its first turn. In either case, the two rules produce the same schedule for every job. They therefore have the same optimality and regret on every such snapshot, irrespective of whether their common schedule is optimal.

The tie convention determines which rule can achieve higher accuracy. Whenever the largest quantum is the smallest minimizer, the covering rule must also choose it, because any smaller covering quantum would attain the same minimum cost and contradict minimality of the largest quantum. The difference in accuracy therefore equals the fraction of snapshots on which only the covering rule matches the label. Breaking ties in favor of the largest minimizer instead credits only the fixed rule on every such snapshot, and no snapshot can favor the covering rule because the largest quantum attains the same cost. Changing the tie convention alone therefore reverses any strict accuracy ranking of the two rules.

\subsection{Cluster trace data and sampling of snapshots}

We drew jobs from Alibaba Cluster Trace v2018 \citep{alibaba2018} and ClusterData 2011 \citep{google2011}. Alibaba service durations are positive differences between end and start times. For Google tasks that eventually finished, we summed scheduled execution intervals across attempts. For both traces, the first recorded start determines arrival time. These durations serve as proxies for service demands, and the benchmark supplies remaining durations directly rather than estimating them.

For each trace, we took one million jobs from 22 disjoint windows spread across arrival ranks. The first 16 windows provided training data, the next three validation data, and the last three test data. Each window ran separately on one simulated server with a 500-second quantum. Within each window, we skipped the first 1,000 decisions with at least two ready jobs, grouped later eligible decisions by window and by the integer part of the base-2 logarithm of queue length, and sampled snapshots proportionally from each group. Each trace provided 900,000 training, 25,000 validation, and 25,000 test snapshots before filtering (\textbf{Section~\ref{sec:2.4}}).

To assign a label, the simulator copied up to 32 jobs from the front of the queue (the visible batch), reset their arrival times to zero, and added up to 50 subsequent arrivals from that window, with zero switching cost. Replaying cluster traffic on one server produced a backlog, with median test queue lengths ranging from 17,391 to 25,693 jobs. After filtering, over 99.9\% of the test queues in each setting exceeded 32 jobs, and no validation or test snapshot included future arrivals. Some Alibaba training snapshots did include future arrivals, so the proof in \textbf{Section~\ref{sec:2.2}} applies only to static batches without future arrivals.

\subsection{Candidate quanta and filtering of snapshots}\label{sec:2.4}

We evaluated two grids of candidate quanta (in seconds) for each trace. The Standard grid contained 5, 10, 20, 30, 50, 75, 100, 150, 200, 300, 500, 750, and 1,000. The Medium grid contained 10, 25, 50, 100, 200, 500, 1,000, 2,000, 5,000, 10,000, 25,000, 50,000, and 100,000. For a given trace, both grids started with the same candidate snapshots. Each grid then excluded snapshots where the difference between the worst and best candidate mean completion times was less than 1\% of the best cost. We refer to the remaining snapshots as evaluated snapshots.

\section{Performance of the fixed and covering rules}\label{sec:3}

\subsection{Exact match and optimal-choice rates}

\begin{figure}[!ht]
\centering
\includegraphics[width=\linewidth]{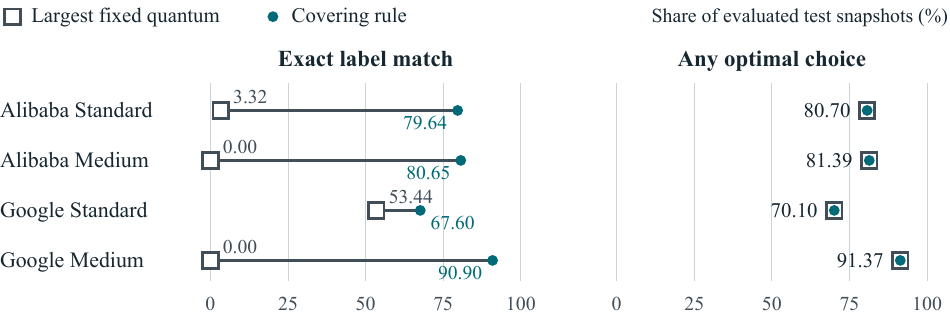}
\caption{Performance of the fixed and covering rules for the evaluated test snapshots. The left panel credits only the smallest minimizing quantum, while the right panel credits every minimizing quantum. Overlapping symbols mark equal rates. Both rules produce identical schedules within each row.}\label{fig:rules}
\end{figure}

\textbf{Figure~\ref{fig:rules}} compares the two rules on exact-match and optimal-choice rates. The difference in exact match was smallest for Google Standard (53.44\% and 67.60\% for the fixed and covering rules, respectively), where only 20.13\% of batches had all jobs within the largest candidate quantum of 1,000 seconds. Both rules necessarily chose the same quantum in the remaining batches.

The largest difference occurred on Google Medium, where every visible job fit within the largest candidate quantum. Of the 24,982 evaluated snapshots, both rules attained the minimum cost in 22,827 (91.37\%). The covering rule matched the recorded label on 22,708 of those optimal snapshots, an exact-match rate of 90.90\% across all 24,982 evaluated snapshots. On the remaining 119 optimal snapshots, a still smaller candidate also attained the minimum. In contrast, the fixed rule matched no labels. Resolving ties in favor of the largest minimizer instead gives the fixed rule 22,827 exact matches, while the covering rule can match at most 119 because each of its 22,708 original matches used a smaller quantum.

\clearpage

\subsection{Relative regret and effect of snapshot filtering}

Both rules incurred the same mean relative regret in each setting: 5.65\% on Alibaba Standard, 5.68\% on Alibaba Medium, 1.78\% on Google Standard, and 3.57\% on Google Medium. These averages give each evaluated snapshot equal weight and thus do not measure the change in turnaround time over a window.

The filter (\textbf{Section~\ref{sec:2.4}}) excluded only 18 Google Medium snapshots. Even if all 18 favored the fixed rule, the covering rule would retain at least 22,690 extra matches out of 25,000, a difference of 90.76 percentage points. By the filter definition, two choices in an excluded snapshot differ in relative regret by less than one percentage point, while both rules have identical regret on all evaluated snapshots. Across all 25,000 snapshots, the absolute difference in mean relative regret is therefore at most 18/25,000 of one percentage point, or 0.00072 percentage points. These bounds require no predictions for the excluded snapshots.

Identical schedules need not be good schedules. In the 2,155 Google Medium snapshots where a smaller quantum strictly improved on the largest, both rules incurred a mean relative regret of 41.43\%, compared with 3.57\% across all 24,982 evaluated snapshots. On those same 2,155 snapshots, identified retrospectively by outcome, mean relative regret was 1.00\% for the order-independent rule (\textbf{Section~\ref{sec:4.1}}) and 5.29\% for the selected neural network model.

\section{Prediction of the quantum for a batch of jobs}

\subsection{Completion time model and order-independent rule}\label{sec:4.1}

For a static batch of $n$ jobs in queue order, let $d_i$ be the remaining duration of job $i$ and $k_i=\lceil d_i/q\rceil$ the number of turns it requires. Before job $i$ finishes, each earlier job gets at most $k_i$ turns and each later job gets at most $k_i-1$. Because a job leaves the queue as soon as its service completes, its contribution to the finish time of job $i$ cannot exceed its own duration, giving
\[
F_i(q) = d_i + \sum_{j<i}\min(d_j,k_i q) + \sum_{j>i}\min(d_j,(k_i-1)q).
\]

Minimizing the mean of these finish times over the grid reproduced all 78,202 validation labels and 86,126 of 86,127 test labels for the evaluated snapshots. The single disagreement arose from a floating-point near-tie. These counts refer to snapshot and grid pairs, so a snapshot can contribute to both grids.

The selected neural network models (\textbf{Section~\ref{sec:4.2}}) do not use queue order. For an analytical comparison using the same durations, suppose that all orderings of the jobs are equally likely. Each other job then precedes job $i$ with probability one half, and linearity of expectation gives
\[
\operatorname{E}[F_i(q)] = d_i + \frac{1}{2}\sum_{j\ne i}\left[\min(d_j,k_i q)+\min(d_j,(k_i-1)q)\right].
\]

The order-independent rule selects the smallest quantum minimizing the mean of these expectations. We evaluate it using the observed job order. Equally likely ordering is an assumption, and minimizing this expected cost need not maximize label accuracy or minimize expected relative regret.

\clearpage

\subsection{Comparison with neural network models}\label{sec:4.2}

We selected models separately for each of the four settings, running 24 trials per architecture across 24 neural network architectures. For ten of these architectures, we compared three configurations over five fits each, including the search fit. Within each architecture, configurations within 0.5 percentage points of the best mean validation accuracy were eligible, and we selected the one with the lowest mean absolute quantum error. Applying the same rule across the ten architecture winners yielded one configuration per setting, for which we completed ten additional fits without repeating selection.

This procedure selected a simplified Mamba-style model \citep{gu2023} in three settings and a hybrid of set attention and a bidirectional long short-term memory (LSTM) network in Alibaba Medium. Both models sorted job durations before sequence processing and took standardized durations and a validity mask as input, with no full-queue statistics. We reused validation data for both early stopping and model selection and set random seeds after weight initialization, so the seed labels alone cannot reproduce the trained weights. The comparison does not isolate the effects of architecture, scaling, or loss.

We evaluated the selected models once on the test set. After inspecting those results, we specified the analytical rules using training and validation data, then evaluated them on the test snapshots and summarized the saved predictions. Accordingly, the comparisons in \textbf{Table~\ref{tab:test}} and the tie analysis in \textbf{Section~\ref{sec:3}} are exploratory.

\begin{table}[!ht]
\caption{Performance of the order-independent rule and the selected neural network model for the evaluated test snapshots. Test size denotes the number of evaluated test snapshots. All scores are percentages. Neural network scores are means over 15 fits.}\label{tab:test}
\centering
\setlength{\tabcolsep}{3pt}
\renewcommand{\arraystretch}{1.14}
\begin{tabular*}{\linewidth}{@{\extracolsep{\fill}}lrrrrrrr@{}}
\toprule
 & & \multicolumn{2}{c}{Label match} & \multicolumn{2}{c}{Optimal choice} & \multicolumn{2}{c}{Mean regret}\\
\cmidrule(lr){3-4}\cmidrule(lr){5-6}\cmidrule(l){7-8}
Trace and grid & Test size & Rule & Neural & Rule & Neural & Rule & Neural\\
\midrule
Alibaba Standard & 21,288 & 90.77 & 84.75 & 91.25 & 86.29 & 0.79 & 1.89 \\
Alibaba Medium & 18,752 & 91.95 & 80.58 & 92.27 & 86.25 & 0.81 & 1.42 \\
Google Standard & 21,105 & 94.94 & 91.15 & 95.06 & 91.88 & 0.11 & 0.23 \\
Google Medium & 24,982 & 96.99 & 94.69 & 97.30 & 95.97 & 0.25 & 0.60 \\
\bottomrule
\end{tabular*}
\end{table}

The analytical rules require exact equality with the minimum cost for a choice to count as optimal, whereas saved predictions allow a relative regret of up to $10^{-12}$. For a fixed quantum of 1,000 seconds on Google Standard, this tolerance adds one optimal choice. Both methods share the same exact-match target.

The order-independent rule achieved a higher exact-match rate and lower mean relative regret than the selected neural network model in each of the 12 window and grid combinations. For example, in the second Alibaba Standard test window, the model matched 72.86\% of labels and the rule matched 83.93\%. In the third window, the corresponding rates were 95.23\% and 96.31\%, respectively. The grids reuse six test windows, and snapshots can share jobs. Moreover, repeated fits on the same windows cannot measure uncertainty across new workloads.

\clearpage

\subsection{Effect of limiting the input to the first 32 jobs}\label{sec:4.3}

Consider the Standard grid with all jobs ready and no further arrivals. The first 30 jobs each require one second, while jobs 31 and 32 require 100 and 14 seconds, respectively. Every candidate quantum completes the first 30 jobs in one pass. Their completion times sum to 465 seconds, and each remaining job waits 30 seconds before the first of them starts.

For the visible batch, the 5-second quantum minimizes the sum of completion times at 668 seconds. Jobs 31 and 32 finish 114 and 29 seconds after the initial 30 seconds, respectively, giving $465+60+114+29=668$. Appending one more 100-second job changes the result: a 5-second quantum then gives a sum of 1,017 seconds, whereas every candidate quantum of at least 100 seconds attains the minimum of 983 seconds. The benchmark assigns the same label to both queues because their first 32 jobs are identical.

This limitation persists even with full-queue summary statistics. For example, appending two jobs of 40 and 100 seconds to the original 32 makes 100 seconds the smallest minimizing quantum, with a total completion time of 1,207 seconds. Reversing the order of those last two jobs makes 20 seconds the unique minimizer, with a total of 1,241 seconds. Both queues share the same visible jobs, queue length, mean, standard deviation, minimum, and maximum, yet they have no optimal quantum in common. Therefore, a deterministic predictor restricted to these inputs must fail on at least one queue, even if it predicts the batch label perfectly. However, this example does not estimate how often such reversals occur in the traces.

\section{Implications for evaluating quantum prediction}

Two quanta with the same mean cost can still differ in which jobs finish early. In other cases, two quanta induce the exact same schedule. For the fixed and covering rules, every job finishes at the same time under both choices. Even a fixed charge per switch would leave these two schedules equivalent, though such a charge could change the costs of other candidates and hence the magnitude of the accuracy gap.

We suggest two diagnostic checks. First, substitute equivalent actions and measure the change in score. Reporting the optimal-choice rate alongside the cost of errors separates failures to reproduce a tie convention from costly decisions. Second, vary information omitted from the label calculation while holding predictor inputs fixed. If doing so changes the preferred action for the full problem, a high score on the restricted task provides limited evidence about that decision.

In this benchmark, each predicted quantum stays fixed until its batch finishes, and predictions do not affect subsequent snapshots. In contrast, an online scheduler would generally need to estimate remaining durations. Assessing its benefit would therefore require following jobs to completion under the scheduler's own decisions.

\clearpage

\section{Conclusions}

We evaluated exact-match accuracy as a performance metric for time quantum prediction in RR scheduling on the Alibaba and Google cluster traces. Across all four test settings, the fixed and covering rules produced identical schedules yet differed in exact-match accuracy by as much as 90.90 percentage points on Google Medium. This discrepancy stemmed solely from the tie convention without altering a single job's completion time.

In an exploratory comparison, the order-independent rule achieved higher exact-match accuracy and lower mean relative regret than the selected neural network model in all four settings. Using constructed queues, we also showed that an optimal quantum for the first 32 jobs can be suboptimal for the full queue. We recommend reporting the optimal-choice rate and mean relative regret alongside exact-match accuracy when evaluating quantum prediction. Because this study relies on offline simulation with known remaining durations, the benefit of quantum prediction for an online scheduler remains an open question.

\section*{Data availability}

The \href{https://github.com/alibaba/clusterdata/blob/master/cluster-trace-v2018/trace_2018.md}{Alibaba Cluster Trace v2018} and \href{https://github.com/google/cluster-data/blob/master/ClusterData2011_2.md}{Google ClusterData 2011} traces are publicly available from their respective providers. Alibaba permits \href{https://github.com/alibaba/clusterdata#our-motivation}{research and study use}, and Google distributes its traces under the \href{https://creativecommons.org/licenses/by/4.0/}{Creative Commons Attribution 4.0 International license}. The accompanying files contain aggregate results and verification code. No raw trace records, model weights, or individual predictions are redistributed.

\section*{Acknowledgments}

The School of Computer Science and Engineering at California State University, San Bernardino provided computing resources.

\section*{Disclosure of AI assistance}

The authors used OpenAI's Codex, Anthropic's Claude, and Google's Gemini for assistance with code, experiments, analysis, and initial draft preparation and revision. The authors take responsibility for the content.

\clearpage

\bibliographystyle{plainnat}

\bibliography{references}

\end{document}